\documentclass[10pt,twocolumn,letterpaper]{article}
\usepackage{mathtools}
\usepackage{amsthm}
\usepackage{calc,amsfonts,amssymb,amsmath,bm,url,color,cite,epstopdf,nicefrac,stmaryrd}
\usepackage{psfrag,float, epstopdf,bbold,mathrsfs}
\usepackage{multirow,comment,tcolorbox}
\usepackage{algorithmic,booktabs}
\usepackage[normalem]{ulem}
\usepackage{dblfloatfix}
\usepackage{mdframed,makecell,gensymb}
\usepackage{wasysym}

\usepackage{ifsym}
\usepackage{pifont}
 \usepackage{cvpr}              

\definecolor{cvprblue}{rgb}{0.21,0.49,0.74}
\usepackage[pagebackref,breaklinks,colorlinks,allcolors=cvprblue]{hyperref}

\def\confName{CVPR}

\title{Beyond Perfect Noise Models: Robust Preference Optimization for Vision-Language Alignment}
\author{Faizul Rakib Sayem \qquad Shahana Ibrahim\\
Department of Electrical and Computer Engineering\\
University of Central Florida, Orlando, FL, USA\\
{\tt\small \{faizulrakib.sayem, shahana.ibrahim\}@ucf.edu}}

\begin{document}
\maketitle
\begin{abstract}
Preference optimization has emerged as an effective approach for aligning foundation models with human preferences and mitigating hallucinations. However, existing methods often assume reliable preference annotations, overlooking the noise and ambiguity inherent in preference feedback. This challenge is particularly pronounced in multimodal settings, where preference errors may arise from visual ambiguity, language priors, and semantic confusion between candidate responses. While explicitly modeling preference corruption offers a principled approach to learning from noisy feedback, accurately characterizing the underlying noise mechanism remains challenging due to its complex and potentially instance-dependent nature. In this work, we propose a robust preference optimization framework for vision-language models (VLMs) that integrates explicit noise correction with adaptive noise-tolerant optimization, reducing reliance on the accuracy of the assumed corruption model.  Experiments under varying levels of preference-label corruption evaluate the effectiveness of our framework in improving the robustness of vision-language alignment, visual grounding, and hallucination mitigation.
\end{abstract}    
\section{Introduction}
\label{sec:intro}

Vision-language models (VLMs) have demonstrated strong capabilities in visual understanding \cite{chen2024sharegpt4v, wang2024qwen2}, multimodal reasoning \cite{yan2025survey, wang2025multimodal}, and instruction following \cite{huang2025visual, sun2024aligning}, yet they often generate plausible responses that are inconsistent with the visual evidence \cite{sahoo2024comprehensive, li2023evaluating, guan2024hallusionbench}. Preference-based post-training approaches \cite{fu2025mitigating, yang2025nullu} have emerged as a promising paradigm for improving their alignment and reducing hallucinations through human \cite{ouyang2022training, yu2024rlhf} or AI feedback \cite{yu2025rlaif, li2024vlfeedback}. In particular, direct preference optimization (DPO) \cite{rafailov2023direct} enables models to learn directly from pairwise response comparisons without explicitly training a reward model, motivating its adoption in multimodal alignment \cite{yang2025mitigating, liu2026mitigating, xing2025re}. However, the effectiveness of preference optimization depends critically on the reliability of these comparisons. Assessing visually grounded responses requires evaluating factual accuracy, image relevance, and reasoning consistency, making preference annotations susceptible to errors \cite{yu2025rlaif}. When such noisy judgments are treated as reliable supervision, preference optimization can reinforce incorrect response rankings and undermine visual grounding \cite{zhu2026vrpo, zhang2025debiasing}. 

\begin{figure}[t]
    \centering
    \includegraphics[width=1\linewidth]{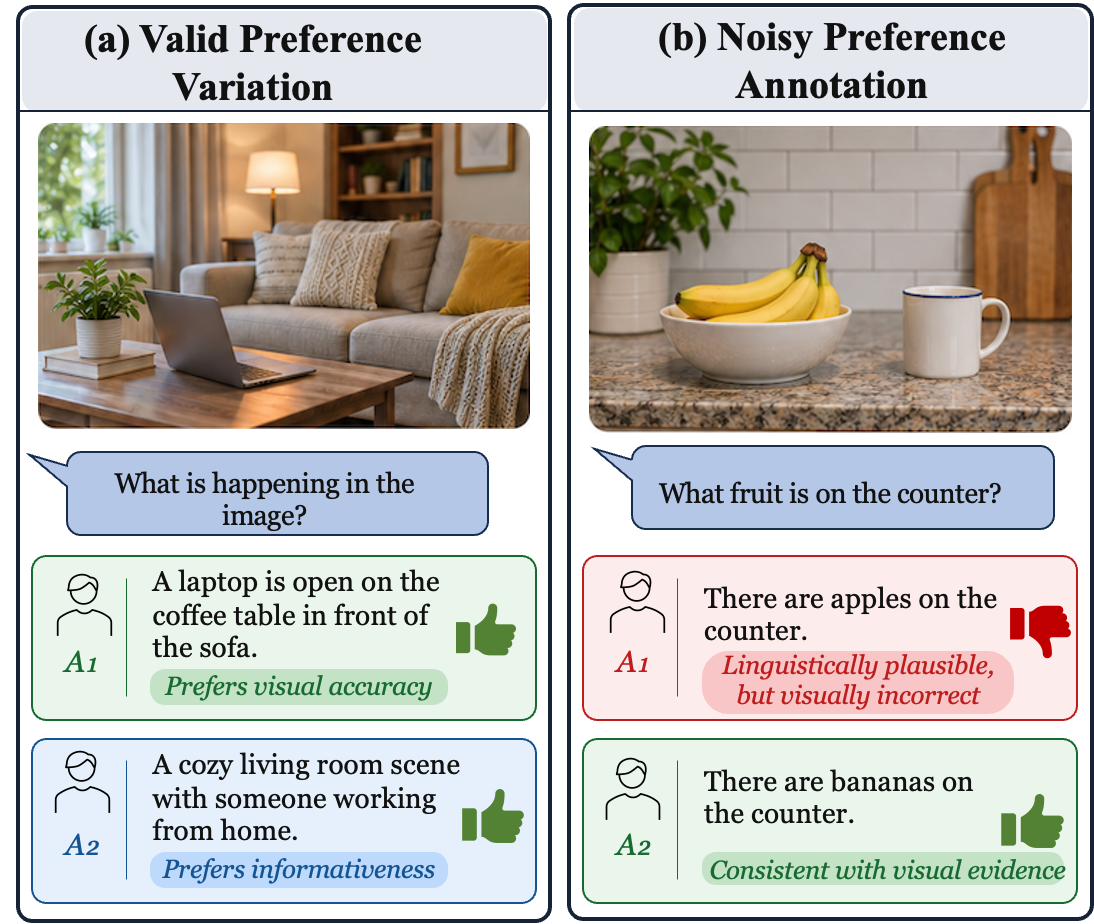}
    \caption{Multimodal preference supervision can be imperfect in different ways, making the preference corruption difficult to model perfectly.}
    \label{fig:noise}
      \vspace{-1mm}
\end{figure}

\noindent
{\bf Challenges of Modeling Multimodal Preference Noise.}
Preference feedback, whether obtained from human annotators or AI-based evaluators, is inherently susceptible to errors and inconsistencies. In multimodal settings, preference judgments involve complex interactions between visual evidence, textual queries, and candidate responses. For instance, visual ambiguity, subtle object attributes, and strong language priors may lead an evaluator to favor a linguistically plausible but visually inconsistent response. Moreover, multiple candidate responses may be equally consistent with the visual evidence while differing in their level of detail or informativeness, giving rise to legitimate preference variations (see Fig.~\ref{fig:noise}). Such challenges are further complicated in AI-generated feedback, which enables scalable preference collection using VLM annotators \cite{vlfeedback, rlaifv}. For example, in claim-level annotation pipelines such as RLAIF-V \cite{rlaifv}, preferences are determined by comparing the numbers of rejected atomic claims in candidate responses. Even under a uniform claim-level error rate, the likelihood of an incorrect pairwise preference can depend on several factors including the number of claims and the difference in their factuality scores. Consequently, the underlying preference corruption mechanism may be substantially more complex than conventional label noise models, making it challenging to accurately characterize preference noise in multimodal alignment.

\noindent
{\bf Learning from Noisy Preferences.}
Learning with noisy labels has been extensively investigated in supervised learning, with existing approaches broadly including noise transition modeling \cite{patrini2017making, xia2020part,natarajan2013learning,li2021provably,Rodrigues2018deep}, robust loss design \cite{zhang2018generalized,wang2019symmetric}, sample selection and reweighting \cite{han2018coteaching}, and noisy-label identification \cite{northcutt2021confident}. Among these approaches, transition-based correction explicitly models the relationship between clean and observed labels, whereas robust losses aim to reduce sensitivity to unreliable supervision.  These approaches have demonstrated strong empirical performance in supervised classification and are supported by theoretical analyses characterizing their robustness under various assumptions about label corruption. These principles have also motivated recent developments in robust preference optimization, including noise-corrected DPO \cite{rdpo, napo} and value-based approaches \cite{vrpo}.

Despite these advances, learning from noisy preferences in multimodal settings remains challenging when the underlying corruption mechanism is not accurately known. Explicit noise correction relies on assumptions about this mechanism, which may not adequately capture the complexity of multimodal preference errors. For instance, conventional global transition matrices \cite{patrini2017making, xia2020part,natarajan2013learning,li2021provably,Rodrigues2018deep} assume fixed label-flipping probabilities across instances, overlooking variations in annotation reliability arising from visual ambiguity, semantic similarity, and subtle differences between candidate responses. While more expressive noise models could capture such dependencies, estimating them reliably from noisy observations alone can be difficult without additional assumptions or clean supervision. These limitations highlight a fundamental challenge in multimodal preference learning:

\begin{center}
\textit{How can we achieve reliable vision-language alignment when the underlying preference noise mechanism is complex and only imperfectly known?}
\end{center}


\noindent
{\bf Our Contributions.}
To address the challenges of learning from noisy multimodal preferences, we propose a robust preference optimization framework named TRIPO
(\underline{\textbf{TR}}ansition probability-\underline{\textbf{I}}nformed Robust \underline{\textbf{P}}reference \underline{\textbf{O}}ptimization).
The key insight of TRIPO is that explicit noise correction and adaptive robust optimization can play complementary roles in learning from noisy preferences. While a tractable noise model accounts for the statistical structure of preference corruption, an adaptive robust objective can mitigate the influence of unreliable comparisons that are not adequately captured by the assumed model. This motivates a \textit{unified objective} that leverages the benefits of explicit noise modeling while reducing reliance on its accuracy. Our key contributions are summarized as follows:
\begin{itemize}
    \item We investigate robust vision-language alignment under imperfect preference-noise modeling, highlighting the limitations of conventional corruption assumptions in capturing complex multimodal annotation errors.

    \item We introduce \textbf{TRIPO}, a unified preference optimization framework that combines explicit transition-based noise correction with reward-margin-adaptive robust learning. This \textit{complementary design} aims to mitigate unreliable supervision that may not be adequately explained by the assumed noise model, without explicitly estimating complex instance-dependent corruption probabilities.

    \item We evaluate TRIPO under varying levels of preference-label corruption and demonstrate substantial improvements in hallucination mitigation. On Object HalBench, TRIPO reduces CHAIR$_s$ from 25.32 to 7.56 on clean preferences and from 51.53 to 13.68 under 50\% symmetric label flipping, compared with standard DPO.
\end{itemize}

\section{Background \& Problem Statement} \label{sec:background}

{\bf Direct Preference Optimization (DPO).} Preference optimization has emerged as an effective paradigm for aligning foundation models with human preferences. Early approaches, particularly \textit{reinforcement learning from human feedback} (RLHF) \cite{christiano2017deep,ouyang2022training}, involve training a reward model from pairwise human preferences, followed by policy optimization using reinforcement learning algorithms such as \textit{proximal policy optimization} (PPO) \cite{schulman2017proximal}. To circumvent the computational overhead of this multi-stage procedure, \textit{direct preference optimization} (DPO) \cite{rafailov2023direct} reformulates reward maximization as a binary cross-entropy objective over pairwise preferences, eliminating the need for explicit reward modeling and reinforcement learning. Originally introduced for aligning large language 
models (LLMs), DPO has subsequently been extended 
to vision-language models (VLMs) to improve visual 
grounding, mitigate hallucinations, and aligning with human preferences 
\cite{wang2024mdpo,zhang2025debiasing}. 

In the multimodal setting, let $x=(v,q)$ denote 
an input comprising an image $v$ and a textual 
query $q$. Given a pair of candidate responses $y_1$ and $y_2$, the Bradley–Terry (BT) preference model \cite{bradley1952rank} expresses the probability of preferring \(y_1\) over \(y_2\) as
\begin{align}
    {\sf Pr}(y_1\succ y_2\mid x) =
\sigma\left(r(x,y_1)-r(x,y_2)\right),
\label{eq:BT}
\end{align}
where $\sigma(\cdot)$ is the sigmoid function and $r(x,y)$ denotes the underlying reward
function. Under the KL-regularized reward maximization, DPO establishes that the reward function is related to the optimal policy $\pi^*$ as follows:
\begin{equation}
\label{eq:reward_policy}
r(x,y)
=
\beta\log\frac{\pi^*(y\mid x)}
{\pi_{\mathrm{ref}}(y\mid x)}
+\beta\log Z(x),
\end{equation}
where
$\pi_{\mathrm{ref}}$ is a fixed reference policy,
$\beta>0$ is a regularization parameter, and
$Z(x)$ is a normalization constant. Substituting 
\eqref{eq:reward_policy} into \eqref{eq:BT} and 
replacing $\pi^*$ with a parameterized policy 
$\pi_\theta$ yields
\begin{equation}
\label{eq:dpo_prob}
\begin{aligned}
{\sf Pr}_\theta(y_1\succ y_2\mid x)
=\sigma\Bigg(
&\beta\log\frac{\pi_\theta(y_1\mid x)}
{\pi_{\mathrm{ref}}(y_1\mid x)}
\\
-&\beta\log\frac{\pi_\theta(y_2\mid x)}
{\pi_{\mathrm{ref}}(y_2\mid x)}
\Bigg).
\end{aligned}
\end{equation}
Leveraging this policy-induced preference probability,
DPO directly optimizes the policy from pairwise
preference feedback. Specifically, given a preference
dataset
$\mathcal{D}=\{(x_i,y_{w,i},y_{l,i})\}_{i=1}^{N}$,
where $y_{w,i}$ and $y_{l,i}$ denote the preferred
and rejected responses, respectively, the DPO
objective minimizes the negative log-likelihood
of the observed preferences as follows:
\begin{equation}
\label{eq:dpo}
\mathcal{L}_{\mathrm{DPO}}(\theta)
=
-\mathbb{E}_{(x,y_w,y_l)\sim\mathcal{D}}
\left[
\log {\sf Pr}_\theta(y_w\succ y_l\mid x)
\right].
\end{equation}

\noindent
{\bf DPO under Preference Noise.}
Standard DPO in \eqref{eq:dpo} optimizes the policy using observed preference
orderings as supervision. However, preference annotations
obtained from human or AI-based evaluators may be
unreliable, particularly in multimodal settings where
visual ambiguity, semantic similarity, and language
priors can lead to incorrect response rankings. To formalize this setting, consider a multimodal comparison $(x,y_1,y_2)$, where $x=(v,q)$. Let $s\in\{0,1\}$ denote the latent clean preference, with $s=1$ indicating $y_1\succ y_2$ and $s=0$ indicating the reverse. Instead of $s$, we observe a potentially corrupted label $\widetilde{s}\in\{0,1\}$, yielding the training dataset
$\widetilde{\mathcal D}=\{(x_i,y_{i,1},y_{i,2},\widetilde{s}_i)\}_{i=1}^{N}$.

The underlying corruption mechanism can be characterized by the conditional transition probabilities
\begin{equation}
\label{eq:true_noise}
T^*_{ab}(x,y_1,y_2)
=
{\sf Pr}(\widetilde{s}=a\mid s=b,x,y_1,y_2),
\end{equation}
where $a,b\in\{0,1\}$. These probabilities may vary across comparisons due to visual ambiguity, semantic similarity, or other factors affecting annotation reliability. Since estimating such instance-dependent corruption probabilities is challenging without access to clean preferences, a tractable approximation is to adopt an instance-independent transition matrix $\bm T\in\mathbb{R}^{2\times 2}$, with each entry given by
\begin{equation}
\label{eq:global_transition}
T_{ab}
=
{\sf Pr}(\widetilde{s}=a\mid s=b),
\qquad a,b\in\{0,1\}.
\end{equation}
While this model captures the aggregate corruption behavior, it cannot represent variations in preference reliability across individual comparisons. Our objective is therefore to learn a robust preference policy that benefits from explicit noise modeling while reducing sensitivity to errors not adequately captured by the assumed noise modeling.

\section{Proposed Approach}
\label{sec:method}

Building on the noisy preference formulation in Sec.~\ref{sec:background}, we introduce TRIPO, a robust preference optimization
framework that combines probabilistic noise correction
with reward-margin-guided robust learning.

\subsection{Probabilistic Preference Noise Modeling}
\label{sec:noise_modeling}

We begin by incorporating a probabilistic model of
preference-label corruption into the DPO framework.
For a multimodal comparison $(x,y_1,y_2)$, let
$p_\theta={\sf Pr}_\theta(s=1\mid x,y_1,y_2)$
denote the latent clean preference probability
induced by the trainable policy $\pi_\theta$,
as defined in \eqref{eq:dpo_prob}.
The corresponding clean preference distribution is given by
\begin{equation}
\bm p_\theta
=
\begin{bmatrix}
1-p_\theta\\
p_\theta
\end{bmatrix},
\end{equation}
where each probability entry  correspond to $s=0$ and $s=1$,
respectively. We approximate the underlying corruption mechanism
using an instance-independent transition matrix
$\bm T\in\mathbb{R}^{2\times2}$, where each entry
$T_{ab}={\sf Pr}(\widetilde{s}=b\mid s=a)$.
By marginalizing over the latent clean preference,
the predicted distribution of observed preference
labels is given by
\begin{equation}
\label{eq:transition_scores}
\bm g_{\theta}
=
\bm T\bm p_\theta,
\qquad
g_{\theta,a}
=
\sum_{b=0}^{1}T_{ab}p_{\theta,b}, ~a \in \{0,1\}.
\end{equation}
Here, $g_{\theta,a}$ is each entry of $\bm g_{\theta}$, representing the predicted probability
of observing preference label $a$ under the
assumed corruption model, and $p_{\theta,a}$ is each entry of $\bm p_{\theta}$. 
Thus, 
$p_\theta$ models the latent preference
distribution, while $\bm T$ characterizes the
relationship between clean and observed
preferences. Note that, the transition matrix $\bm T$ is constrained to have nonnegative entries
with each column summing to one, ensuring valid
transition probabilities. The corresponding
negative log-likelihood of the observed
preferences is
\begin{equation}
\label{eq:tm_loss}
\mathcal{L}_{\mathrm{TM}}(\theta,\bm T)
=
-\mathbb{E}_{(x,y_1,y_2, \tilde{s})\sim\widetilde{\mathcal D}}
\left[\log g_{\theta,\widetilde{s}}\right].
\end{equation}
When $\bm T=\bm I$, this objective reduces to
standard DPO in \eqref{eq:dpo}.
 However, when the assumed transition model does not
fully characterize the underlying corruption process,
the logarithmic objective may still assign substantial
optimization influence to low-probability observations,
including potentially corrupted preferences.
This motivates a robust objective that
adaptively reduces the influence of such observations
during policy optimization.

\subsection{Beyond the Assumed Noise Model}
\label{sec:tripo}

Although transition-based correction provides a
probabilistic model of preference corruption, its
effectiveness depends on how accurately the assumed
transition matrix $\bm T$ captures the underlying
noise mechanism. To improve robustness against
potential model misspecification, we incorporate
the generalized cross-entropy (GCE) loss
\cite{zhang2018generalized}, originally proposed
for learning with noisy labels in classification settings, into the
transition-corrected preference objective:
\begin{equation}
\label{eq:tripo}
\mathcal{L}_{\mathrm{TRIPO}}(\theta, \bm T)
=
\mathbb{E}_{(x,y_1,y_2,\widetilde{s})
\sim\widetilde{\mathcal D}}
\left[
\frac{1-g_{\theta,\widetilde{s}}^\gamma}
{\gamma}
\right],
\end{equation}
where $g_{\theta,\widetilde{s}}$ denotes the
predicted probability of the observed preference
label, as defined in \eqref{eq:transition_scores}. The parameter $\gamma\in(0,1]$ controls the
degree of noise tolerance. As $\gamma\rightarrow0$,
GCE recovers the negative log-likelihood
(binary cross-entropy) loss, whereas $\gamma=1$
corresponds to the mean absolute error (MAE)
loss for one-hot labels, up to a constant
scaling factor. GCE therefore provides a
continuum between cross-entropy and MAE,
balancing the ability to learn from informative
examples with robustness to noisy annotations.
Unlike cross-entropy, whose loss grows without
bound as the predicted probability of the
observed label approaches zero, GCE is bounded
for any fixed $\gamma>0$. Moreover, increasing
$\gamma$ reduces the relative gradient contribution
of low-probability observations, limiting the
influence of potentially corrupted preferences.
Applying GCE to the transition-corrected
probabilities allows TRIPO to combine explicit
noise modeling with robustness against
preferences not adequately explained by
the assumed transition matrix.

However, the
appropriate degree of robustness may vary across different samples during
training. We therefore adapt the GCE
parameter based on the policy-induced reward margins,
which quantify its agreement with the observed
preference labels. Specifically, we characterize
this agreement using the signed reward margin \cite{napo}
\begin{equation}
\label{eq:signed_margin}
m_i
=
(2\widetilde{s}_i-1)
\frac{r_\theta(x_i,y_{i,1})
-r_\theta(x_i,y_{i,2})}{\beta},
\end{equation}
where $r_\theta$ denotes the implicit DPO reward.
A positive margin indicates that the policy favors
the observed preference, whereas a negative margin
indicates disagreement. Using this relationship, we adapt the
robustness parameter $\gamma$ in \eqref{eq:tripo} as follows:
\begin{equation}
\label{eq:adaptive_gamma}
\gamma_{i}
=
1-\sigma\left(
\alpha m_i
\right)
\end{equation}
where $\alpha>0$ controls the sensitivity to
reward margins. This adaptation increases robustness
when the policy exhibits greater disagreement
with observed preferences and gradually recovers
logarithmic preference fitting as agreement improves.

\subsection{Gradient Analysis of TRIPO}
\label{sec:gradient_analysis}

We next analyze how TRIPO regulates the influence of
individual preference comparisons during optimization.
For comparison $i$, let
$g_i=g_{\theta,\widetilde{s}_i}$ denote the
transition-corrected probability of its observed
preference label. The corresponding negative
log-likelihood and TRIPO losses are
\begin{equation}
\ell_{\mathrm{TM},i}=-\log g_i,
\qquad
\ell_{\mathrm{TRIPO},i}
=\frac{1-g_i^{\gamma_i}}{\gamma_i}.
\end{equation}
Treating $\gamma_i$ as constant during gradient
computation, we obtain
\begin{equation}
\label{eq:gradient_reweight}
\nabla_\theta\ell_{\mathrm{TRIPO},i}
=
\underbrace{g_i^{\gamma_i}}_{w_i}
\nabla_\theta\ell_{\mathrm{TM},i}.
\end{equation}

Since $g_i\in[0,1]$ and $\gamma_i>0$,
the weighting factor satisfies $0\leq w_i\leq1$.
Thus, TRIPO attenuates the gradient contribution
of each comparison relative to the logarithmic
objective. In particular, low-probability
preferences receive stronger attenuation,
with the degree of attenuation further
modulated by the instance-adaptive parameter
$\gamma_i$. This limits the influence of
potentially corrupted preferences that are
not adequately explained by the assumed
transition matrix.

\section{Experiments}

\begin{table*}[t]
\centering
{%
\caption{Main results with LLaVA-v1.5-7B as the base and policy model, compared with prior methods (\textit{top}). \textit{Bottom:} methods trained on identical RLAIF-V preferences and hyperparameters. Object HalBench reports response-level (CHAIR$_s$) and mention-level (CHAIR$_i$) hallucination rates. MMHal-Bench reports the response score (0--6) and hallucination rate (Hall.). AMBER reports object-level CHAIRs, object coverage (Cover.), hallucinated-response rate (HalRate), and overlap with human cognitive hallucinations (Cog.).}
}
\label{tab:main}
\resizebox{\textwidth}{!}{%
\begin{tabular}{l cc cc cccc}
\toprule
\multirow{2}{*}{\textbf{Model}}
& \multicolumn{2}{c}{\makecell{\textbf{Object} \textbf{HalBench}}}
& \multicolumn{2}{c}{\makecell{\textbf{MMHal}\textbf{Bench}}}
& \multicolumn{4}{c}{\textbf{AMBER}} \\
\cmidrule(lr){2-3}\cmidrule(lr){4-5}\cmidrule(lr){6-9}
& CHAIR .$\downarrow$ & CHAIRi $\downarrow$ & Score $\uparrow$ & Hall.$\downarrow$ & CHAIRs $\downarrow$ & Cover. $\uparrow$ & HalRate $\downarrow$ & Cog. $\downarrow$ \\
\midrule
\midrule

LLaVA-v1.5-7B        & 54.5 & 27.8 & 2.11 & 0.54 & 8.5& 50.9 & 37.6 & 4.2 \\

\quad+ HA-DPO~\cite{zhao2025beyond}   & 39.9 & 19.9 & 1.97 & 0.60 & 6.7 & 49.8 &30.9 & 3.3  \\
\quad+ HALVA \cite{sarkar2405mitigating} & - & - & 2.25 & 0.54 & 6.6 & 53.0 & 32.2 & 3.4  \\
\quad+ MDPO (RLAIF-V) \cite{wang2024mdpo}  & 35.3 & 10.5 & 3.28 & 0.42 & 4.2 & 53.1 & 22.4 & 2.2\\
\quad+ NAPO (RLAIF-V-Bias) \cite{zhang2025debiasing} & 25.7 & 6.2 & 3.31 & 0.35 & 4.0 & 54.1 & 20.7 & 1.4 \\

\quad+ B-APO ~\cite{zhao2026b}              & 24.8 & 5.9 & 3.36 & 0.33 & 3.8 & 54.8 & 19.9 & 1.3\\

\midrule
LLaVA-v1.5-7B        & 54.5 & 27.8 & 2.11 & 0.54 & 8.5& 50.9 & 37.6 & 4.2 \\
\quad + DPO RLAIF-V             & 25.3 & 12.1 & 3.17 & 0.40 & 4.3 &  53.7 & 21.7 & 2.1 \\
\quad +GCE-DPO (RLAIF-V)             & 9.8 & 5.3  & 3.08 & 0.45 & 3.1 & \textbf{49.1} & 16.0 &1.6 \\
\quad +\textbf{TRIPO (Ours)}                & \textbf{7.6} & \textbf{3.9} & \textbf{3.15} & \textbf{0.36} & \textbf{2.5} & 48.7 & \textbf{12.1} & \textbf{1.2}  \\

\bottomrule

\end{tabular}}
\end{table*}
\begin{table*}[t]
\centering
\caption{Robustness to synthetic preference noise with LLaVA-v1.5-7B as the base and policy model. The preference label of each RLAIF-V pair is symmetrically flipped at the given rate; \textit{Clean} uses the original preference pairs of RLAIF-V dataset.}
\label{tab:main}
\begin{tabular}{ll cc cc cccc}
\toprule
\multirow{2}{*}{\textbf{Preference}} & \multirow{2}{*}{\textbf{Method}}
& \multicolumn{2}{c}{\makecell{\textbf{Object}\textbf{HalBench}}}
& \multicolumn{2}{c}{\makecell{\textbf{MMHal}\textbf{Bench}}}
& \multicolumn{4}{c}{\textbf{AMBER}} \\
\cmidrule(lr){3-4}\cmidrule(lr){5-6}\cmidrule(lr){7-10}
& & CHAIR $\downarrow$ & CHAIRi $\downarrow$ & Score $\uparrow$& Hall.$\downarrow$ & CHAIRs $\downarrow$ & Cover. $\uparrow$ & HalRate $\downarrow$ & Cog. $\downarrow$ \\
\midrule
\midrule
\multirow{3}{*}{Clean}
  & DPO     &25.3 & 12.1 & 3.17 & 0.40 & 4.3 &  53.7 & 21.7 & 2.1 \\
  & GCE-DPO    & 9.8 & 5.3 & 3.08 & 0.45 & 3.1 & 49.1 & 16.0 &1.6 \\
  & TRIPO &7.6 & 3.9 & 3.15 & 0.36 & 2.5 & 48.7 & 12.1 & 1.2 \\
\midrule
\multirow{3}{*}{10\% noisy}
  & DPO     & 27.5 & 13.4 & 2.98 & 0.50 & 4.8 &  50.7 & 23.7 & 2.3 \\
  & GCE-DPO    & 11.6 & 6.0 & 2.85 & 0.47 & 3.0 & 49.5 & 15.8 & 1.3 \\
  & TRIPO & 7.9 & 4.0 & 3.04 & 0.40 & 2.6 & 49.3 & 12.3 & 1.2 \\
\midrule
\multirow{3}{*}{20\% noisy}
  & DPO     & 30.1 & 16.0 & 2.95 & 0.52 & 4.6 & 49.8 & 23.5 & 2.1 \\
  & GCE-DPO    & 11.9 & 5.2 & 2.74 & 0.49 & 3.0 & 47.8 & 13.9 & 1.3 \\
  & TRIPO & 8.4 & 4.2 & 3.00 & 0.44 & 2.5 & 46.1 & 10.6 & 1.1
\\
\midrule
\multirow{3}{*}{30\% noisy}
  & DPO     &44.2 & 22.3 & 2.71 & 0.51 & 6.3 & 48.7 & 28.4 & 3.3
 \\
  & GCE-DPO    & 12.9 & 6.3 & 2.94 & 0.45 & 2.7 & 42.5 & 11.2 & 1.0 \\
  & TRIPO & 9.3 & 4.6 & 3.03 & 0.45& 2.6 & 43.1 & 10.4 & 1.1
 \\
\midrule
\multirow{3}{*}{40\% noisy}
  & DPO     & 49.0 & 24.7 & 2.44 & 0.56 & 6.9 & 50.3 & 32.1 & 3.8 \\
  & GCE-DPO    & 14.5 & 7.5 & 2.98 & 0.49 & 3.3 & 40.4 & 10.9 & 0.9 \\
  & TRIPO & 12.4 & 6.9 & 3.01 & 0.47 & 3.3 & 42.8 & 10.8 & 0.9
\\
\midrule
\multirow{3}{*}{50\% noisy}
& DPO   & 51.5 & 21.5 & 2.74 & 0.56 & 6.1 & 45.9 & 29.8 & 3.8 \\
  & GCE-DPO   & 20.2 & 10.4 & 2.70 & 0.53 & 3.3 & 39.0 & 11.8 & 0.9 \\
  & TRIPO & 13.8 & 7.4  & 2.69 & 0.52 & 3.1 & 42.7 & 10.4 & 0.8 \\
\bottomrule
\label{tab:noise}

\end{tabular}
\end{table*}
\paragraph{Implementation details.}
Following RLAIF-V \cite{yu2025rlaif}, and NaPO \cite{zhang2025debiasing} , we use LLaVA-v1.5-7B \cite{liu2024improved} as the base model, and policy model, train on RLAIF-V preference data. We set the preference regularization coefficient $\beta$ to $0.1$ and train for one epoch with a batch size of four, using learning rates of $5\times10^{-7}$ for the policy model and $10^{-3}$ for the transition matrix learning network. To evaluate robustness to noisy preferences, we introduce symmetric label noise by flipping each pairwise preference label with probability $\rho \in \{0.1, 0.2, 0.3, 0.4, 0.5\}$, independently of its original pairs. Our method learns a $2\times2$ transition matrix to model preference label noise, initialized as
$T=\left[\begin{smallmatrix}0.7 & 0.3 \\ 0.3 & 0.7\end{smallmatrix}\right]$.
We jointly optimize the transition matrix and the policy model, adapting the noise-robustness coefficient $q$ using the reward margin, as described in Sec.~\ref{sec:method}.

\begin{table}[t]
\centering
\caption{Performance comparison on Object HalBench with TM-DPO where LLaVA-v1.5-7B serves as the policy model. TM-DPO adds the transition-matrix based noise mitigation to the standard DPO loss, without TRIPO's instance dependent noise tolerant loss.  TM-DPO lowers CHAIR$_s$ by 1.8--2.5 points at every noise rate.}
\label{tab:noise_tm}
\begin{tabular}{ll cc}
\toprule
\multirow{2}{*}{\textbf{Preference}} & \multirow{2}{*}{\textbf{Method}}
& \multicolumn{2}{c}{\textbf{Object HalBench}} \\
\cmidrule(lr){3-4}
& & CHAIR $\downarrow$ & CHAIRi $\downarrow$ \\
\midrule
\midrule
\multirow{3}{*}{Clean}
  & DPO   & 25.3 & 12.1 \\
  & TM-DPO  & \textbf{22.8}  & {11.2}  \\
\midrule
\multirow{3}{*}{10\% noisy}
  & DPO   & 27.5 & 13.4 \\
  & TM-DPO  & \textbf{25.5} & \textbf{12.6}  \\
\midrule
\multirow{3}{*}{20\% noisy}
  & DPO   & 30.1 & 16.0 \\
  & TM-DPO & \textbf{28.3} & \textbf{14.7} \\
\midrule
\multirow{3}{*}{30\% noisy}
  & DPO   & 44.2 & 22.3 \\
  & TM-DPO  & \textbf{41.8} & \textbf{21.6}  \\
\bottomrule
\end{tabular}
\vspace{-1mm}
\end{table}

\paragraph{Baseline approaches.}
We primarily compare our proposed approach with standard DPO and GCE-DPO (dervied from NaPO \cite{zhang2025debiasing}) using LLaVA-v1.5-7B model and RLAIF-V preference dataset \cite{yu2025rlaif} for training. DPO directly optimizes the observed preference orderings, whereas NaPO \cite{zhang2025debiasing}  makes DPO more robust to noisy preferences by replacing its cross-entropy loss with a generalized cross-entropy loss that down-weights low reward margins, likely mislabeled pairs. Thus it adapts the strength of this robustness to the estimated noise level. 
 Without the constructed modality-bias pairs, applying NaPO's loss directly to the original preference pairs yields GCE-DPO with a dynamic $q$ that depends on the reward margin. We use this GCE-DPO variant as one of our primary baselines.
We evaluate the robustness of our proposed approach under different symmetric preference noise rates ranging from $10\%$ to $50\%$, showing the benefit of instance independent transition-matrix noise mitigation over these baselines. We further compare our method with HA-DPO \cite{zhao2025beyond}, HALVA \cite{sarkar2405mitigating}, MDPO \cite{wang2024mdpo}, NaPO \cite{zhang2025debiasing},  trained on RLAIF-V-Bias, and B-APO \cite{zhao2026b}, which employ different strategies for multimodal preference alignment and hallucination mitigation. 
HA-DPO formulates hallucination mitigation as preference learning using style-consistent factual and hallucinated response pairs. HALVA constructs hallucinated alternatives through generative data augmentation and applies token-level contrastive tuning to favor factual tokens. MDPO jointly optimizes response and image preferences to strengthen visual conditioning, with a reward anchor to prevent decreases in the likelihood of chosen responses. B-APO generates hard negatives through bias-targeted adversarial perturbations in latent space and aligns the model to favor clean responses over adversarial alternatives.
\paragraph{Evaluation benchmarks.}
We evaluate our method on three benchmarks for multimodal hallucination and response quality. \textbf{Object HalBench} \cite{rohrbach2018object} assesses object hallucination in image descriptions. Following RLAIF-V and NaPO, we evaluate 300 images using eight diverse prompts and report response-level (CHAIR$_s$) and object-mention-level (CHAIR$_i$) hallucination rates \cite{yu2025rlaif}. \textbf{AMBER} \cite{wang2023amber} provides detailed object annotations for 1,004 images. We evaluate its generative task using the official evaluation tool and report CHAIR, object coverage, hallucinated-response rate, and cognitive hallucination, which measures overlap between model hallucinations and human hallucination tendencies. \textbf{MMHalBench} \cite{sun2024aligning} evaluates visually grounded question answering across eight question categories and 12 object topics. It uses GPT-4 \cite{achiam2023gpt} to assess response quality on a scale from zero to six and determine the hallucination rate. Higher response quality and object coverage indicate better performance, while lower hallucination metrics indicate stronger visual grounding.

\begin{figure*}[t]
  \centering
\includegraphics[width=\linewidth]{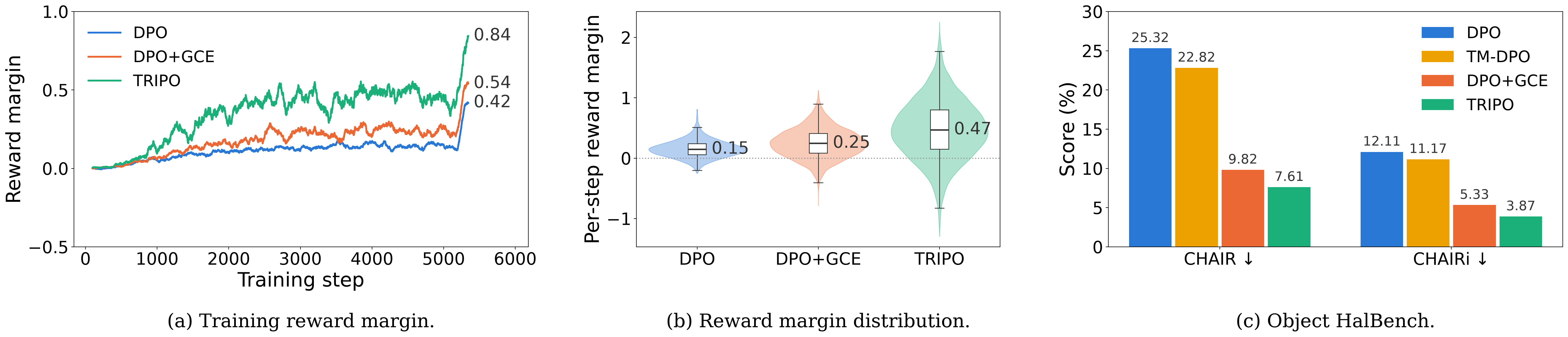}
  \caption{\textbf{Preference optimization and hallucination performance.} (a) Reward margins throughout training and (b) their distributions across training steps for DPO, GCE-DPO, and TRIPO. (c) Response-level and object-level hallucination rates on Object HalBench. TRIPO achieves larger reward margins and lower hallucination rates than the compared baselines.}
  \label{fig:myfigure2}
\end{figure*}

\begin{figure*}[t]
  \centering
\includegraphics[width=\linewidth]{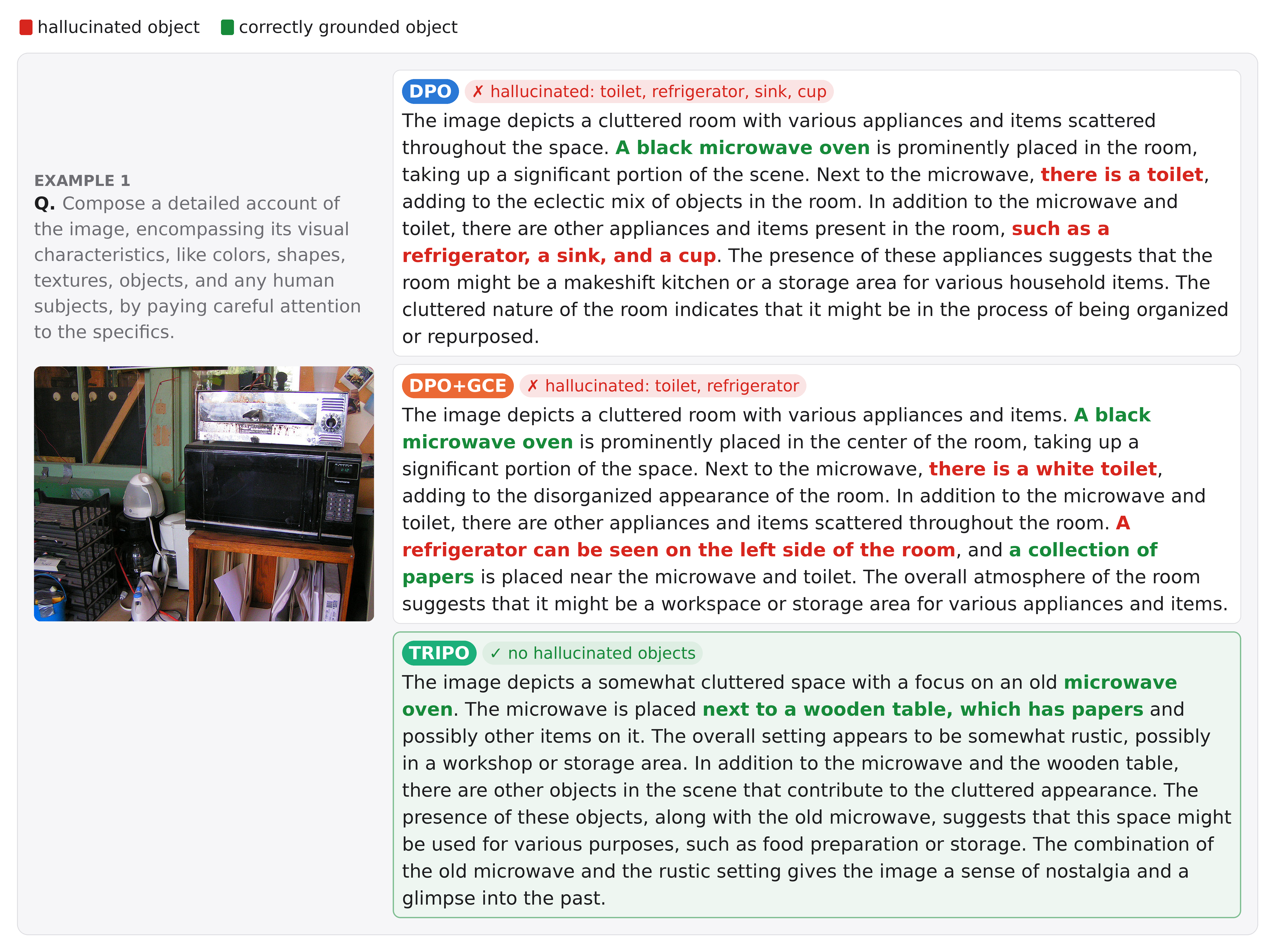}
\caption{\textbf{Qualitative comparison of DPO, GCE-DPO, and TRIPO.} Given the same image and prompt, DPO and GCE-DPO introduce hallucinated  objects, such as a toilet and refrigerator, whereas TRIPO avoids these object hallucinations. Red and green indicate hallucinated and correctly grounded object mentions, respectively.} \label{fig:myfigure}
\vspace{-2mm}
\end{figure*}

\subsection{Main Results}
\label{sec:main_results}

Table  \ref{tab:main} presents our main experimental results, showing that TRIPO obtained superior performance across Object HalBench, MMHalBench, and AMBER benchmarks compared with other baselines. Our instance-independent transition matrix helps mitigate the effects of noisy rewards during training when combined with noise-tolerant probabilistic preference optimization. It is also evident from Table \ref{tab:noise} of noisy preference experiments that the improvements over GCE-DPO suggest that modeling preference corruption through a learnable transition matrix provides additional benefits beyond a robust objective loss function  alone. On Object HalBench, TRIPO significantly reduces both response-level and object-level hallucination compared with DPO and GCE-DPO, demonstrating improved visual grounding. TRIPO also reduces hallucinated responses and cognitive hallucination on AMBER and achieves a lower hallucination rate on MMHalBench while maintaining competitive response quality.

\subsection{Robustness to Noisy Preferences}
\label{sec:noise_robustness}

Table~\ref{tab:noise} evaluates robustness under symmetric preference noise. As noisy  annotation increases, DPO exhibits substantial degradation, indicating its sensitivity to unreliable preference orderings. GCE-DPO alleviates this degradation through noise-tolerant optimization, while TRIPO further reduces both response-level and object-level hallucination on Object HalBench across all evaluated noise levels. Under 50\% noise, TRIPO reduces CHAIR$_s$ from 20.2 to 13.8 points and CHAIR$_i$ from 10.4 to 7.4  points compared with GCE-DPO. These improvements suggest that explicitly modeling preference corruption complements a robust objective, although neither component eliminates the effects of severe noise.

TRIPO also matches or reduces hallucination rates relative to GCE-DPO across all evaluated noise levels on MMHalBench, while generally achieving higher response quality. On AMBER, the gains are more dependent on the metric and corruption level: GCE-DPO achieves lower hallucinated-response rates at some intermediate noise levels, whereas TRIPO consistently improves the CHAIR metric. At 50\% noise, TRIPO also increases object coverage from 39.0 to 42.7 points while reducing the hallucinated-response rate from 11.8 to 10.4 points. This joint improvement suggests that its robustness is not simply attributable to omitting visual content, but reflects a better balance between factual grounding and descriptive coverage.

\begin{figure}[t]
  \centering
\includegraphics[width=\linewidth]{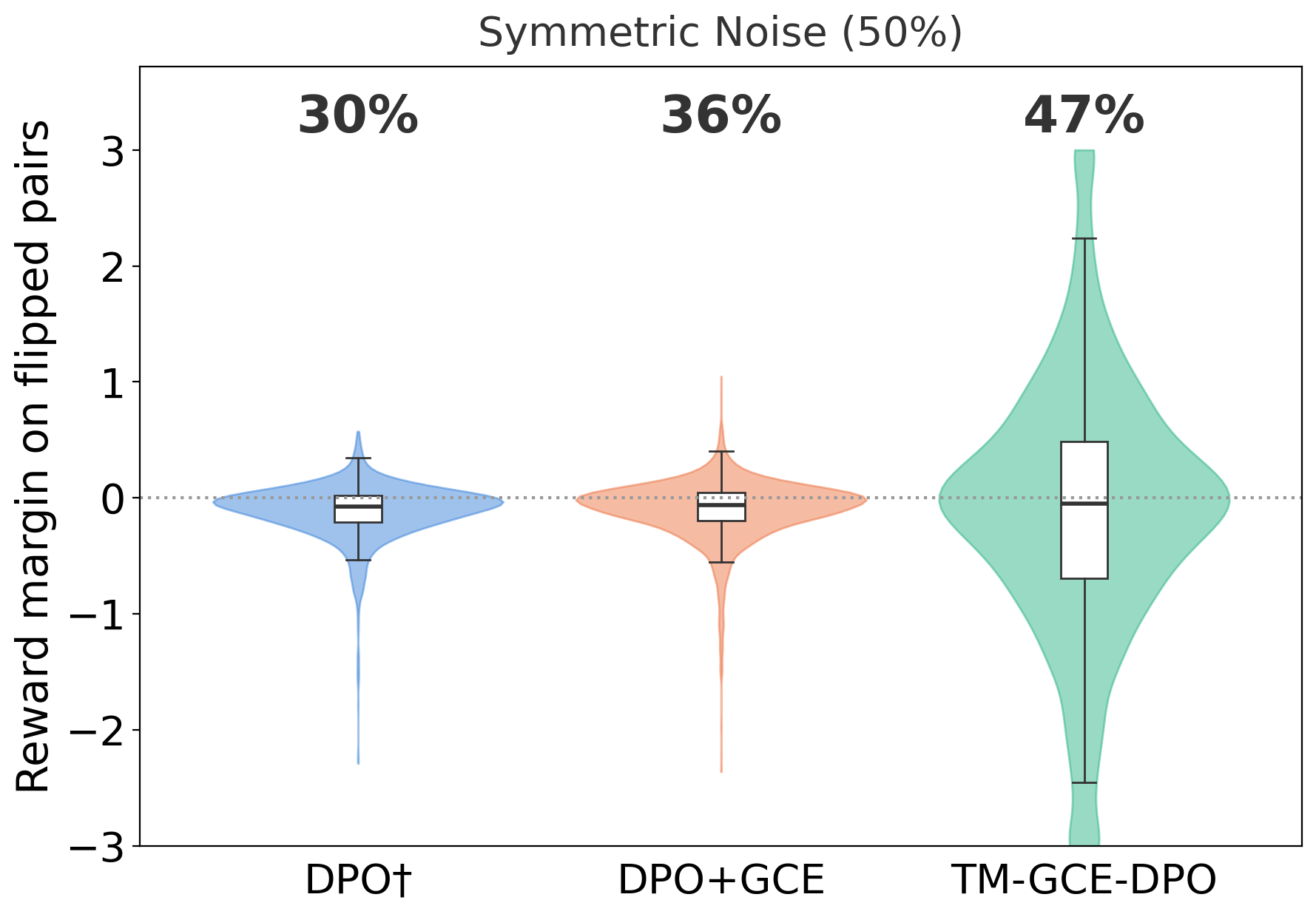}
  \caption{Distribution of reward margins on flipped training pairs under 50\% symmetric noise, with the percentage of pairs where each model still prefers the truly better response}
  \label{fig:myfigure4}
  \vspace{-2mm}
\end{figure}

Figure~\ref{fig:myfigure4} compares reward margins on flipped training pairs under 50\% symmetric label noise, measured relative to the original preference ordering. Positive margins indicate agreement with the original preference, whereas negative margins indicate agreement with the noisy annotation. DPO$^\dagger$ retains the original ordering on only 30\% of these pairs, while DPO+GCE increases this proportion to 36\%, suggesting that the robust objective alone only partially limits fitting to corrupted labels. TM-GCE-DPO raises this proportion to 47\%, indicating less systematic agreement with the injected noisy pairs during training. TRIPO substantially outperforms, and preserves the original ordering on 47\% of flipped pairs, outperforming DPO$^\dagger$ and DPO+GCE by 17 and 11 percentage points, respectively. This indicates greater resistance to fitting corrupted preference labels.
\subsection{Effect of Transition-Matrix in DPO}
\label{sec:transition_ablation}

Table~\ref{tab:noise_tm} compares DPO with TM-DPO to examine the contribution of transition-matrix correction. TM-DPO consistently reduces response-level and object-level hallucination across all evaluated noise rates. Improvements on the original preferences also suggest benefits in handling imperfect AI-generated feedback \cite{rlaifv,zhang2025debiasing}. However, both methods degrade substantially as corruption increases, indicating that transition correction alone provides limited robustness. Under 30\% noise, TM-DPO reduces CHAIR$_s$ from 44.2 to 41.8  points but remains substantially worse than its clean-preference counterpart. TRIPO achieves considerably lower hallucination than TM-DPO and further improves upon GCE-DPO, which uses a noise-tolerant objective without transition correction. These comparisons support combining explicit preference-noise modeling with robust optimization to mitigate unreliable supervision.

\subsection{Further Analysis}
\paragraph{Preference Optimization and Visual Grounding}
Figure~\ref{fig:myfigure2} compares models trained on the original RLAIF-V preference dataset without  label corruption. Figure~\ref{fig:myfigure2} shows the difference between chosen and rejected implicit reward margin. TRIPO maintains larger margins than DPO and GCE-DPO through most of training, indicating stronger separation between preferred and rejected responses. Figure~\ref{fig:myfigure2} (b) confirms this trend over the second half of training: TRIPO achieves a higher median reward margin than GCE-DPO and DPO, although its margins exhibit greater variability. Figure~\ref{fig:myfigure2} (c) shows that TRIPO also achieves the lowest response-level and object-level hallucination rates on Object HalBench, outperforming DPO, TM-DPO, and GCE-DPO. Together, these results associate stronger training-time preference separation with improved visual grounding at evaluation.\\

Figure~\ref{fig:myfigure} compares model responses generated by DPO, GCE-DPO, and TRIPO for the same image and question prompt. Although DPO correctly identifies the microwave, it introduced hallucinated objects, including a toilet, refrigerator, sink, and cup. GCE-DPO avoids some of these hallucinations but still incorrectly mentions a toilet and refrigerator. TRIPO avoids these unsupported object mentions while retaining visible details, including the microwave, wooden furniture, and papers. This example illustrates improved object grounding rather than merely a shorter or less detailed response. Furthermore, TRIPO  includes  statements about the scene's purpose, highlighting the distinction between avoiding object hallucinations and ensuring that every generated claim is visually supported.

\section{Conclusion}
\label{sec:conclusion}

We presented TRIPO, a robust preference optimization framework that combines learnable transition-matrix correction with an adaptive noise-tolerant objective for vision-language alignment. Experiments on Object HalBench, MMHalBench, and AMBER demonstrate improved hallucination mitigation over DPO and GCE-DPO while retaining competitive response quality. Under symmetric preference corruption, TRIPO consistently reduces response-level and object-level hallucination on Object HalBench, supporting the complementary roles of explicit noise modeling and robust optimization. Ablation studies further show that transition correction alone provides limited robustness, highlighting the value of integrating both components. Future work will extend the evaluation to broader model families and naturally occurring annotation errors.

\subsection*{LLM Usage Statement}
We used AI assistant for two tasks. First, we used AI for most of the initial coding pipeline  and debug our coding errors. Second,  We used AI to drafting and revising texts our writing . However, we didn't use any AI assistant to generate experimental results, data, or labels.
 Experimental results were obtained by executing the research code created by ourself, rather than generated by the assistant. The authors reviewed the AI-assisted work and take responsibility for the final text, code, results, and claims.
{
    \small
    \bibliographystyle{ieeenat_fullname}
    \bibliography{main}
}
\clearpage
\setcounter{page}{1}
\maketitlesupplementary

\paragraph{Instance-dependent preference noise.}
Symmetric noise with flipping corrupts every pair with equal probability, regardless of labeling difficulty, whereas human and AI annotators disagree mostly on ambiguous pairs. We model this by tying the flip probability to the reference model's margin. For each pair $(x, y_w, y_l)$ in RLAIF-V ($83{,}132$ pairs), we compute
\begin{equation}
  m = \log \pi_{\mathrm{ref}}(y_w \mid x) - \log \pi_{\mathrm{ref}}(y_l \mid x),
\end{equation}
where $\pi_{\mathrm{ref}}$ is LLaVA-1.5-7B before preference optimization. A margin near zero means the reference model is indifferent between the two responses. To generate the instance-dependent preference noise, each pair is flipped with probability
\begin{equation}
  \rho(m) = \tfrac{1}{2}\exp\!\big(-(m/\sigma)^2\big),
  \label{eq:idflip}
\end{equation}
which peaks at $0.5$ for $m = 0$ and decays as $|m|$ grows, so no pair is more likely flipped than kept. For each target rate $\eta \in \{0.1, 0.2, 0.3, 0.4\}$, we calibrate $\sigma \in \{0.054, 0.120, 0.216, 0.413\}$ so that the dataset-average $\rho$ equals $\eta$. We then draw $z \sim \mathrm{Bernoulli}(\rho(m))$ and swap $y_w$ and $y_l$ when $z = 1$, giving realized flip rates of $10\%$, $20\%$, $30\%$, and $40\%$. Unlike symmetric noise, this scheme concentrates corruption on ambiguous pairs and leaves confidently separated pairs largely intact.

\paragraph{Robustness to instance-dependent noise.}
Table~\ref{tab:noise_idp} shows that TRIPO achieves the
lowest sentence- and instance-level CHAIR on ObjectHalBench at every
evaluated noise level. The gap between TRIPO and GCE-DPO widens as noise
increases, with sentence-level CHAIR reaching $13.01$ for TRIPO and
$23.55$ for GCE-DPO at $40\%$ noise. On AMBER, TRIPO has the lowest
hallucination rate at every noise level with available baseline results,
while DPO retains the highest object coverage at those levels. Results
on MMHalBench are more mixed, with the best method varying across noise
levels and metrics. Overall, TRIPO's most consistent gains are in reducing
object hallucinations.
\begin{table*}[h]
\centering
\caption{Robustness to instance-dependent preference noise on LLaVA-1.5-7B trained on RLAIF-V. Each pair is flipped with probability $\rho(m)$ in~\eqref{eq:idflip}, which concentrates corruption on pairs with small reference margins; rows report realized flip rates from 10\% to 40\%. }
\begin{tabular}{ll cc cc cccc}
\toprule
\multirow{2}{*}{\textbf{Preference}} & \multirow{2}{*}{\textbf{Method}}
& \multicolumn{2}{c}{\makecell{\textbf{Object}\textbf{HalBench}}}
& \multicolumn{2}{c}{\makecell{\textbf{MMHal}\textbf{Bench}}}
& \multicolumn{4}{c}{\textbf{AMBER}} \\
\cmidrule(lr){3-4}\cmidrule(lr){5-6}\cmidrule(lr){7-10}
& & CHAIR $\downarrow$ & CHAIRi $\downarrow$ & Score $\uparrow$& Hall.$\downarrow$ & CHAIRs $\downarrow$ & Cover. $\uparrow$ & HalRate $\downarrow$ & Cog. $\downarrow$ \\
\midrule
\midrule
\multirow{3}{*}{Clean}
  & DPO     &25.3 & 12.1 & 3.17 & 0.40 & 4.3 &  53.7 & 21.7 & 2.1 \\
  & GCE-DPO    & 9.8 & 5.3 & 3.08 & 0.45 & 3.1 & 49.1 & 16.0 &1.6 \\
  & TRIPO &7.6 & 3.87 & 3.15 & 0.36 & 2.52 & 48.64 & 12.1 & 1.2 \\
\midrule
\multirow{3}{*}{10\% noisy}
  & DPO     & 26.9 & 13.8 & 2.43 & 0.58 & 4.8 & 50.5 & 24.2 & 2.3 \\
  & GCE-DPO    & 9.7 & 4.9   & 2.62 & 0.47 & 3.1 & 47.5 & 15.3& 1.6 \\
  & TRIPO & 7.8 & 4.3 &  2.47 & 0.49&2.7 & 49.0 & 13.2 & 1.3 \\
\midrule
\multirow{3}{*}{20\% noisy}
  & DPO     & 40.8 & 20.1 & 2.54 & 0.53 & 6.4 & 50.9 & 31.5 & 3.1 \\
  & GCE-DPO    & 9.9 & 5.4 & 2.45 & 0.55 & 3.2 &44.2 & 14.2 & 1.6 \\
  & TRIPO & 8.2 & 4.3 & 2.57 & 0.53 & 3.2 & 44.4 & 13.8 & 1.7 \\
\\
\midrule
\multirow{3}{*}{30\% noisy}

  & DPO     & 44.3 & 22.9& 2.68 & 0.55 & 7.2 & 51.3 & 34.8 & 3.8 \\
  & GCE-DPO    & 12.3 & 6.3 & 3.21 & 0.44 & 3.4 & 49.6 & 16.0 & 1.7` \\
  & TRIPO & 8.94 & 4.6 & 2.95 & 0.45 & 3.4 & 44.6 & 13.7 & 1.8 \\
 \\
\midrule
\multirow{3}{*}{40\% noisy}
  & DPO     & 48.8 & 22.7 & 2.79 & 0.56 & 8.1 & 51.1 & 36.2 & 4.3 \\
  & GCE-DPO    & 23.6 & 11.6 & 2.63 & 0.57 & 3.7 & 48.4 & 16.3 & 1.2 \\
  & TRIPO & 13.1 & 6.2 & 2.66 & 0.55 & 2.8 & 48.1 &13.9 & 1.1 \\
\\

\bottomrule
\end{tabular}
\label{tab:noise_idp}
\end{table*}
\begin{figure*}[h]
  \centering
  \resizebox{0.9\linewidth}{!}{%
    \includegraphics{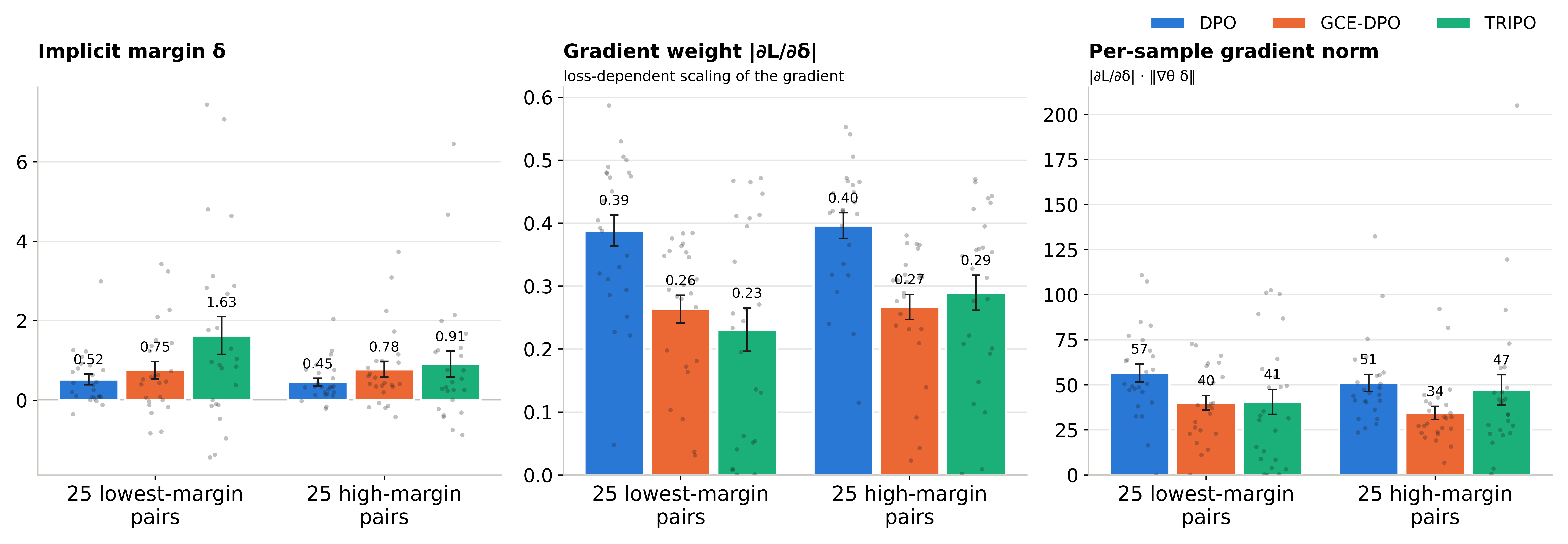}%
  }
\caption{Implicit margin $\delta$, gradient weight $\left|\partial\mathcal{L}/\partial\delta\right|$, and per-sample gradient norm $\left|\partial\mathcal{L}/\partial\delta\right|\|\nabla_\theta\delta\|$ after training DPO, GCE-DPO, and TRIPO with the same 10\% label flips. We randomly sample 50 correctly labeled pairs, split evenly between the bottom  and top absolute reference reward margins. Dots represent individual pairs.}
  \label{fig:myfigure5}
\end{figure*}
\\

Figure~\ref{fig:myfigure5} compares DPO, GCE-DPO, and TRIPO after training with  10\% symmetric noise. For each pair $(x, y_w, y_l)$, we compute the implicit margin
\begin{equation}
    \delta = \beta \left( \log \frac{\pi_\theta(y_w \mid x)}{\pi_{\mathrm{ref}}(y_w \mid x)} - \log \frac{\pi_\theta(y_l \mid x)}{\pi_{\mathrm{ref}}(y_l \mid x)} \right),
    \label{eq:implicit_margin}
\end{equation}
\ie, the argument of $\sigma(\cdot)$ in ~\eqref{eq:dpo_prob} evaluated at $(y_w, y_l)$
We examine 50 preference pairs, divided evenly into low- and high-reference-margin groups. TRIPO achieves the largest implicit margin $\delta$ in both groups, indicating stronger separation of the preferred and rejected responses.  
The gradient weight $|\partial\mathcal{L}/\partial\delta|$ sets how strongly the loss scales each pair's update. Both GCE-DPO and TRIPO assign lower average gradient weights, $\left|\partial\mathcal{L}/\partial\delta\right|$, than DPO, reducing their sensitivity to individual pairs. For DPO it equals $\sigma(-\delta)$ and stays near 0.4 in both groups. GCE-DPO lowers this weight by about 33\% in both groups (0.26 and 0.27), whereas TRIPO lowers it by 41\% on low-margin pairs (0.23) and by 28\% on high-margin pairs (0.29), so it damps ambiguous pairs more strongly. TRIPO's weights also vary more from pair to pair, which is consistent with its instance-adaptive robustness parameter $\gamma_i$ in~\eqref{eq:gradient_reweight}.
\\
The per-sample gradient norm $|\partial\mathcal{L}/\partial\delta|\,\|\nabla_\theta\delta\|$ equals $\|\nabla_\theta\mathcal{L}\|$ and splits each pair's update magnitude into a loss-dependent weight and a response-level sensitivity $\|\nabla_\theta\delta\|$. DPO yields the largest average norms in both groups (57 and 51). GCE-DPO lowers them by 30\% and 33\% (40 and 34) because its weight stays nearly constant at 0.26--0.27. TRIPO lowers the norm by 28\% on low-margin pairs (41) but only by 8\% on high-margin pairs (47), because its weight rises from 0.23 to 0.29, so it damps updates from ambiguous pairs while keeping the learning signal from well-separated ones. Dividing the average norm by the average weight gives a rough estimate of $\|\nabla_\theta\delta\|$, which is larger on low-margin pairs for all three methods (146--178 vs.\ 126--162), so the lower norms of DPO and GCE-DPO on high-margin pairs come from response-level gradients rather than from loss weighting. Together, these observations show that TRIPO combines stronger preference separation with reduced loss sensitivity. 

Table \ref{tab:noise_13B} reports results on LLaVA-1.5-13B trained with clean preference data. Even with clean preference labels, TRIPO trained with  LLaVA-1.5-13B model gives the lowest hallucination on all three benchmarks. On ObjectHalBench, TRIPO nearly halves CHAIR relative to GCE-DPO and achieves the lowest  hallucination rate with AI -generated preference pairs. On MMHalBench, it improves both the overall score and the hallucination rate relative to GCE-DPO. On AMBER, TRIPO achieves the lowest hallucination rates while keeping object coverage close to that of standard DPO, suggesting that its gains come with only a small reduction in coverage.

\begin{table*}[t]
\centering
\caption{Robustness to clean preference data with LLaVA-1.5-13B as the policy model. }
\begin{tabular}{ll cc cc cccc}
\toprule
\multirow{2}{*}{\textbf{Preference}} & \multirow{2}{*}{\textbf{Method}}
& \multicolumn{2}{c}{\makecell{\textbf{Object}\textbf{HalBench}}}
& \multicolumn{2}{c}{\makecell{\textbf{MMHal}\textbf{Bench}}}
& \multicolumn{4}{c}{\textbf{AMBER}} \\
\cmidrule(lr){3-4}\cmidrule(lr){5-6}\cmidrule(lr){7-10}
& & CHAIR $\downarrow$ & CHAIRi $\downarrow$ & Score $\uparrow$& Hall.$\downarrow$ & CHAIRs $\downarrow$ & Cover. $\uparrow$ & HalRate $\downarrow$ & Cog. $\downarrow$ \\
\midrule
\midrule
\multirow{3}{*}{Clean}
  & DPO        & 22.5 & 10.5 & 2.59   & 0.52   & 3.3 & 50.0 & 15.7 & 1.4 \\
  & GCE-DPO    & 12.1 & 5.7  & 2.79 & 0.46 & 2.5 & 48.3 & 12.4 & 1.2 \\
  & TRIPO & 6.4  & 3.4  & 2.95 & 0.41 & 2.1 & 49.1 & 9.9  & 1.0 \\

\bottomrule
\end{tabular}
\label{tab:noise_13B}
\end{table*}

\end{document}